\documentclass[11pt]{article}
\usepackage[letterpaper,margin=1in]{geometry}
\usepackage{fontspec}
\usepackage{amsmath,amssymb}
\usepackage{graphicx,booktabs,xcolor,microtype}
\usepackage[numbers,sort&compress]{natbib}
\usepackage[font=small,labelfont=bf]{caption}
\usepackage[hidelinks,pdfusetitle]{hyperref}
\usepackage{listings}
\usepackage{pdflscape}
\graphicspath{{figures/}}
\newcommand{\ShuffleSnap}{ShuffleSnap}
\newcommand{\panel}[2]{\par\begin{center}\begin{minipage}{\linewidth}\centering
  \includegraphics[width=\linewidth]{#1}\captionof{figure}{#2}\end{minipage}\end{center}}

\title{\ShuffleSnap: strided windowed exact reassignment\\for point-to-grid layout}
\author{Kyle McDonald}
\date{}

\begin{document}
\maketitle

\begin{abstract}
Giving each point of a 2D embedding its own grid cell with the least total squared
displacement is a linear assignment problem too large for dense solvers at $10^5$ points.
\ShuffleSnap, inspired by Shellsort, solves small exact assignment problems in windows whose
cells lie a stride apart, and shrinks the stride to one. Against certified optima it comes
within hundredths of a percent on clustered layouts, including real UMAP embeddings, in
seconds. Its errors are loops of one-cell shifts that no window can see, which make uniform
points, concave masks and surplus cells hard. Its layouts also make the exact problem sparse:
started from one, an auction on about 30 candidate cells per point certifies the optimum of
$10^5$ points in seconds.
\end{abstract}

\section{From points to cells}

An image collection is often shown by embedding the items in the plane, for example with
t-SNE or UMAP~\citep{vandermaaten2008tsne,mcinnes2018umap}, and placing each thumbnail in
its own grid cell. Rounding every point to its nearest cell causes collisions and holes, so
the cells must be assigned jointly: we seek the assignment $\sigma$ of points $p_i$ to
distinct cells $c_{\sigma(i)}$ that minimizes $\sum_i \lVert p_i - c_{\sigma(i)}\rVert^2$.
This linear assignment problem, also a discrete optimal-transport
problem~\citep{peyre2019computational}, is solved exactly by dense
solvers~\citep{kuhn1955hungarian,jonker1987shortest} that need the full cost matrix: 80\,GB
at $10^5$ points. Practical tools instead split the cloud recursively, like
RasterFairy~\citep{klingemann2015rasterfairy}, or merge randomized partitions, like
BSP-OT~\citep{genest2025bspot}.

\ShuffleSnap\ borrows from Shellsort~\citep{shell1959highspeed}, which sorts interleaved
subsequences at a shrinking gap. It solves only small assignment problems, but exactly,
with their cells spread across the grid first and brought together later
(Figure~\ref{fig:schematic}). We measure its gaps against a solver that proves optimality
on the same instances, and report where it fails as well as where it works.

\panel{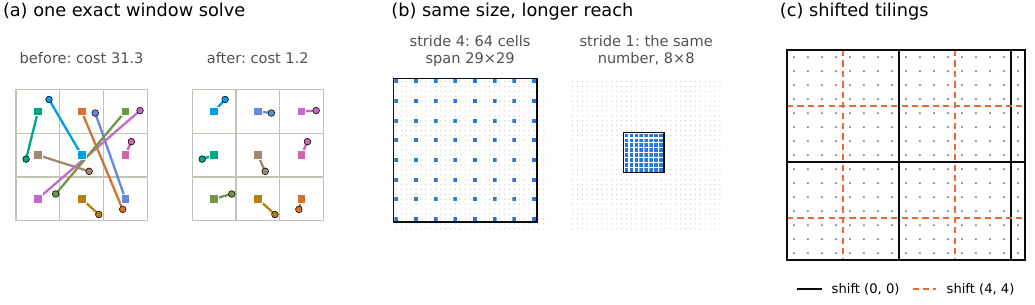}{(a)~A window collects the points that occupy its cells and
reassigns them among the same cells by an exact linear assignment. (b)~At stride $s$ a
window takes every $s$-th row and column: it keeps 64 cells but spans $7s+1$ cells per
axis, so points can travel far. Strides shrink from left to right. (c)~Each subgrid is
tiled four times, shifted by half a window, so that points can cross every window
border.\label{fig:schematic}}

\clearpage

\section{Coarse to fine}

\ShuffleSnap\ starts from a random assignment. At stride $s$ we keep every $s$-th row
and every $s$-th column of the grid, which splits it into $s^2$ interleaved subgrids, one
for each choice of first row and first column. Each subgrid is cut into windows of
$8\times8$ of its cells. In every window, the current occupants are reassigned among the
window's cells by solving a linear assignment problem of at most $64\times64$ exactly,
with costs taken from the original point coordinates. The new assignment replaces the old
one only if it lowers the window's cost by more than a relative $10^{-12}$, so the layout
stays valid, its cost never increases, and ties cannot cause cycles.

A round tiles every subgrid four times, shifted by $(0,0)$, $(0,4)$, $(4,0)$ and $(4,4)$.
Windows that cross an edge are clipped, not dropped. The windows of one tiling are disjoint, so they are solved in parallel. On an
axis of length $L$ the first stride is the smallest power of two with $8s\ge L$, which
makes the first windows span the grid. After each round the stride is divided by $\sqrt2$
 and rounded; at stride 1, rounds
repeat until one moves no point. Each level costs about the same, linear in the number of
cells, and the no-move stop is a fixed point of the windows, not a proof of optimality.
We chose the ratio $\sqrt2$ experimentally: no ratio between 1.1 and 3 was clearly better.
Larger windows ended closer to the optimum in every test, but took longer to reach any
cost that a smaller window also reached. Besides the default
$8\times8$ we offer $5\times5$ (\emph{fast}) and $12\times12$ (\emph{quality}).

\panel{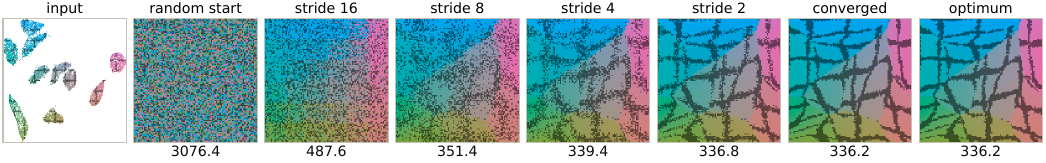}{Progress on 10{,}000 points of a UMAP embedding of MNIST
digits~\citep{lecun1998gradient} (every second stride shown). Every point keeps the color
of its input position, and the dark bands are graph-paper lines drawn on the input: both
travel with the points. Numbers are the mean squared displacement in cells$^2$.\label{fig:progress}}

\paragraph{Targets and implementation.} A target can be any set of cells: a rectangle, a
disk, the shape of a letter. Each axis has its own stride, masked cells never enter a
window, and empty cells do, so with more cells than points the solver also chooses which
cells stay empty. The kernel is C++; a 55-line NumPy version (Appendix~\ref{app:reference}) reproduces it exactly.
At coarse strides a window's points often form one distant cluster that all prefer the same
corner cell, which stalls generic solvers. Starting each exact solve from closed-form duals
of per-axis optimal transport (sorting) leaves results unchanged but makes window solves 2--5
times faster, enough for $8\times8$ windows at BSP-OT's running time.

\paragraph{Certified optima.} A \ShuffleSnap\ layout makes the exact problem sparse: we
keep each point's 12 nearest cells and the $5\times5$ cells around its cell in the layout
(about 30) and solve that problem by an $\varepsilon$-scaling
auction~\citep{bertsekas1988auction}, started from prices that integrate the layout's
displacement field. It may miss an edge, so we check against the dense problem, whose
cost any cell potentials $v$ bound from below:
\[
  \mathrm{LB}(v)=\sum_i \min_j\bigl(\lVert p_i-c_j\rVert^2-v_j\bigr)+\sum_j v_j-(M-N)\max_j v_j ,
\]
where $M\ge N$ is the number of cells. We evaluate the bound over \emph{all} cells at the
auction's prices, add every edge it shows to be missing, repair along shortest augmenting
paths, and repeat until the bound meets the cost. Then no assignment of the dense problem
is cheaper, whatever the start. It certified every benchmark instance (up to $2\times10^5$
points); all gaps below use these optima.

\clearpage

\section{Evidence and limits}

\panel{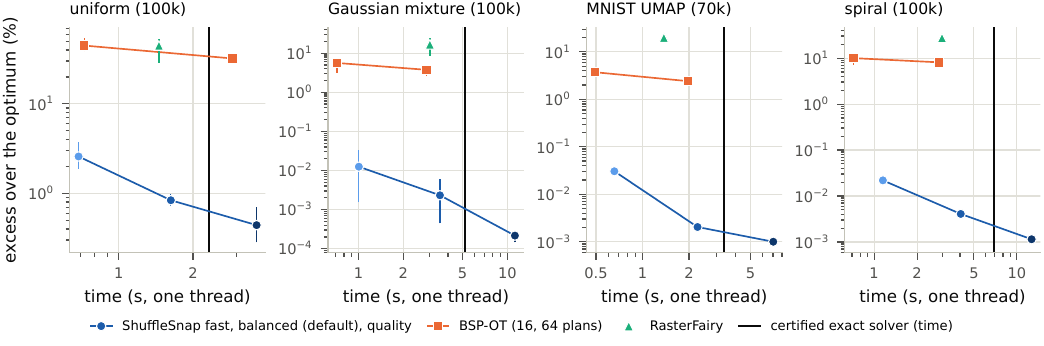}{Excess over the certified optimum against time on one core: means
over three instances (for MNIST, three runs on one embedding), bars for the range. The
\ShuffleSnap\ presets use $5\times5$, $8\times8$ (default) and
$12\times12$ windows, left to right. The vertical line is the time of the exact
solver, start included.\label{fig:summary}}

We ran ten synthetic distributions with $10^5$ points and the complete UMAP embeddings
of MNIST and Fashion-MNIST~\citep{xiao2017fashion} (70{,}000 points each). All methods received identical inputs, and times include
each method's own preparation. Figure~\ref{fig:summary} shows three and MNIST.

On clustered data, the kind of layout that embeddings produce, \ShuffleSnap\ is close to
optimal. It is within 0.06\% of the optimum on nine of the ten distributions and takes
a median of 2.3\,s on one core, or 0.19\,s on 24 threads. On the two real embeddings it is
within 0.002\% of the optimum, and its layouts are visually indistinguishable from the
optimal ones (Figure~\ref{fig:visual}). At equal time it beats BSP-OT on most inputs: the fast preset (0.77\,s) is
closer to the optimum than BSP-OT with 16 plans (0.71\,s) on eight of ten distributions,
and the default (2.3\,s) than 64 plans (2.9\,s) on nine; on uniform points they are at 2.6\%
and 0.84\%, against 45\% and 32\%. RasterFairy is 17--425\% above the optimum on seven. Displacement is not the
whole story, though: on the real embeddings BSP-OT stays within a few percent of the
optimal displacement yet halves the share of grid neighbours that were input
neighbours: it scrambles local order.

\ShuffleSnap\ is a local search, and its failures follow from that. Its errors form a few long closed loops in which every point is shifted by
about one cell. Such a loop is optimal inside every window that sees only part of it, and
a strided window cannot shift a point by one cell. We built inputs on which the method
never moves while the optimum costs zero: its relative excess is unbounded. Those inputs need a start
the method never chooses. From random starts the result is predictable: on 50 clouds of $10^4$
uniform points, 50 random starts each, the excess per point was nearly log-normal and alike on
every cloud, with 90\% of runs at 0.55--1.38\%. On uniform
points the loops grow with $N$: the excess rises from 0.1\% at $10^3$ points to 0.84\% at
$10^5$ and 1.3\% at $10^6$. Concave masks and grids with a few surplus cells are harder:
with uniform points, 1.4\% on a blocky S-shaped mask (BSP-OT: 9.3\%) and 3.1\% with under a row of surplus cells.

The default preset also converged on a billion points of a random walk
(Appendix~\ref{app:billion}), in 1\,h\,43\,min using 53\,GiB; no optimum is known
at that size, so this shows that the method scales, not how close it comes.
Started from the default preset, the exact solver took a median of 6.7\,s on one core at
$10^5$ points; on 24 threads it certified $10^6$ uniform points in 21\,s and
$10^7$ in six minutes. When a proven optimum is worth that wait, it is the better
choice; \ShuffleSnap\ remains the fast answer, the exact solver's start,
and the method for larger sizes and tighter budgets.
Code: \href{https://github.com/kylemcdonald/shufflesnap}{\nolinkurl{github.com/kylemcdonald/shufflesnap}} (PyPI: \texttt{shufflesnap}); results and figure scripts:
\href{https://github.com/kylemcdonald/shufflesnap-paper}{\nolinkurl{github.com/kylemcdonald/shufflesnap-paper}}.
\label{page:body-end}

\clearpage
\bibliographystyle{plainnat}
\bibliography{refs}

\begin{thebibliography}{11}
\providecommand{\natexlab}[1]{#1}
\providecommand{\url}[1]{\texttt{#1}}
\expandafter\ifx\csname urlstyle\endcsname\relax
  \providecommand{\doi}[1]{doi: #1}\else
  \providecommand{\doi}{doi: \begingroup \urlstyle{rm}\Url}\fi

\bibitem[Bertsekas(1988)]{bertsekas1988auction}
Dimitri~P. Bertsekas.
\newblock The auction algorithm: A distributed relaxation method for the
  assignment problem.
\newblock \emph{Annals of Operations Research}, 14\penalty0 (1):\penalty0
  105--123, 1988.
\newblock \doi{10.1007/BF02186476}.
\newblock URL \url{https://doi.org/10.1007/BF02186476}.

\bibitem[Genest et~al.(2025)Genest, Bonneel, Nivoliers, and
  Coeurjolly]{genest2025bspot}
Baptiste Genest, Nicolas Bonneel, Vincent Nivoliers, and David Coeurjolly.
\newblock {BSP-OT}: Sparse transport plans between discrete measures in
  loglinear time.
\newblock \emph{ACM Transactions on Graphics}, 44\penalty0 (6):\penalty0 1--15,
  December 2025.
\newblock \doi{10.1145/3763281}.
\newblock URL \url{https://doi.org/10.1145/3763281}.
\newblock Proc. SIGGRAPH Asia 2025.

\bibitem[Jonker and Volgenant(1987)]{jonker1987shortest}
R.~Jonker and A.~Volgenant.
\newblock A shortest augmenting path algorithm for dense and sparse linear
  assignment problems.
\newblock \emph{Computing}, 38\penalty0 (4):\penalty0 325--340, 1987.
\newblock \doi{10.1007/BF02278710}.
\newblock URL \url{https://doi.org/10.1007/BF02278710}.

\bibitem[Klingemann(2015)]{klingemann2015rasterfairy}
Mario Klingemann.
\newblock {RasterFairy}.
\newblock \url{https://github.com/Quasimondo/RasterFairy}, 2015.
\newblock URL \url{https://github.com/Quasimondo/RasterFairy}.
\newblock GitHub repository created 2016-01-22; latest PyPI release of
  \texttt{rasterfairy} is 1.0.6 (2019-04-29). Accessed 2026-09-23.

\bibitem[Kuhn(1955)]{kuhn1955hungarian}
Harold~W. Kuhn.
\newblock The {Hungarian} method for the assignment problem.
\newblock \emph{Naval Research Logistics Quarterly}, 2\penalty0
  (1--2):\penalty0 83--97, 1955.
\newblock \doi{10.1002/nav.3800020109}.
\newblock URL \url{https://doi.org/10.1002/nav.3800020109}.

\bibitem[LeCun et~al.(1998)LeCun, Bottou, Bengio, and
  Haffner]{lecun1998gradient}
Yann LeCun, L{\'e}on Bottou, Yoshua Bengio, and Patrick Haffner.
\newblock Gradient-based learning applied to document recognition.
\newblock \emph{Proceedings of the IEEE}, 86\penalty0 (11):\penalty0
  2278--2324, 1998.
\newblock \doi{10.1109/5.726791}.
\newblock URL \url{https://doi.org/10.1109/5.726791}.

\bibitem[McInnes et~al.(2018)McInnes, Healy, and Melville]{mcinnes2018umap}
Leland McInnes, John Healy, and James Melville.
\newblock {UMAP}: Uniform manifold approximation and projection for dimension
  reduction, 2018.
\newblock URL \url{https://arxiv.org/abs/1802.03426}.

\bibitem[Peyr{\'e} and Cuturi(2019)]{peyre2019computational}
Gabriel Peyr{\'e} and Marco Cuturi.
\newblock Computational optimal transport with applications to data sciences.
\newblock \emph{Foundations and Trends in Machine Learning}, 11\penalty0
  (5--6):\penalty0 355--607, 2019.
\newblock \doi{10.1561/2200000073}.
\newblock URL \url{https://doi.org/10.1561/2200000073}.

\bibitem[Shell(1959)]{shell1959highspeed}
Donald~L. Shell.
\newblock A high-speed sorting procedure.
\newblock \emph{Communications of the ACM}, 2\penalty0 (7):\penalty0 30--32,
  1959.
\newblock \doi{10.1145/368370.368387}.
\newblock URL \url{https://doi.org/10.1145/368370.368387}.

\bibitem[van~der Maaten and Hinton(2008)]{vandermaaten2008tsne}
Laurens van~der Maaten and Geoffrey Hinton.
\newblock Visualizing data using {t-SNE}.
\newblock \emph{Journal of Machine Learning Research}, 9\penalty0
  (86):\penalty0 2579--2605, 2008.
\newblock URL \url{https://jmlr.org/papers/v9/vandermaaten08a.html}.

\bibitem[Xiao et~al.(2017)Xiao, Rasul, and Vollgraf]{xiao2017fashion}
Han Xiao, Kashif Rasul, and Roland Vollgraf.
\newblock {Fashion-MNIST}: a novel image dataset for benchmarking machine
  learning algorithms, 2017.
\newblock URL \url{https://arxiv.org/abs/1708.07747}.

\end{thebibliography}

\clearpage
\appendix
\section{Real embeddings}

\panel{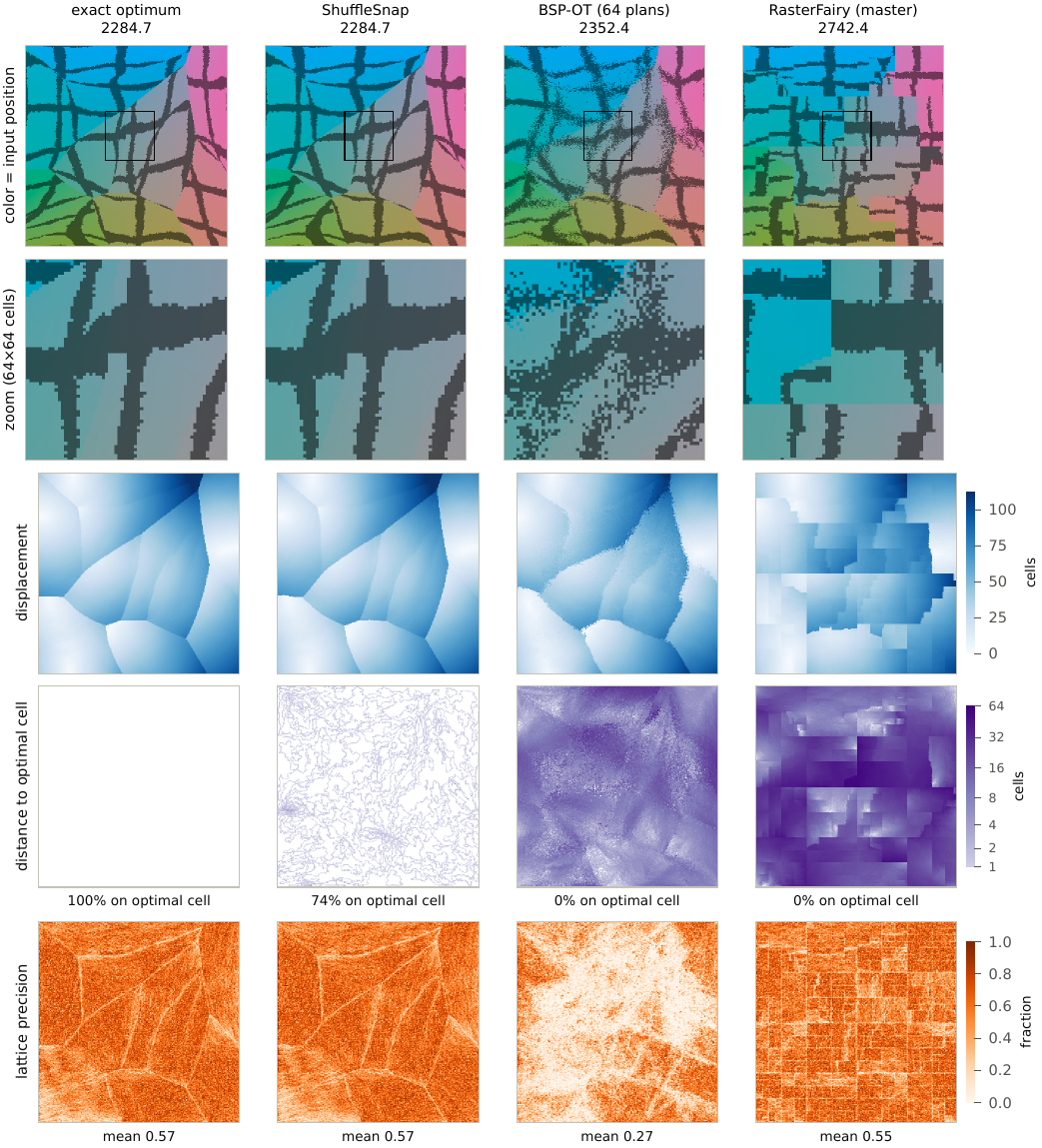}{All 70{,}000 MNIST digits, UMAP layout snapped to a $265\times265$
grid. Colors and graph-paper lines encode input position as in Figure~\ref{fig:progress};
numbers are the mean squared displacement in cells$^2$. Rows: the full grid, the
$64\times64$ box enlarged, each point's displacement, its distance to its cell in the
certified optimum (log scale; white is the optimal cell), and lattice precision (the fraction
of a point's occupied 8-neighbour cells holding one of its 8 nearest input neighbours).
\ShuffleSnap\ leaves 74\% of the points on their optimal cell, and its errors are thin
loops of one-cell shifts. BSP-OT stays within 3\% of the optimal displacement, yet its median
point is 8 cells from its optimal cell, and it halves lattice precision;
RasterFairy breaks the lines at rectangular seams.\label{fig:visual}}

\clearpage
\section{A billion points}
\label{app:billion}

\panel{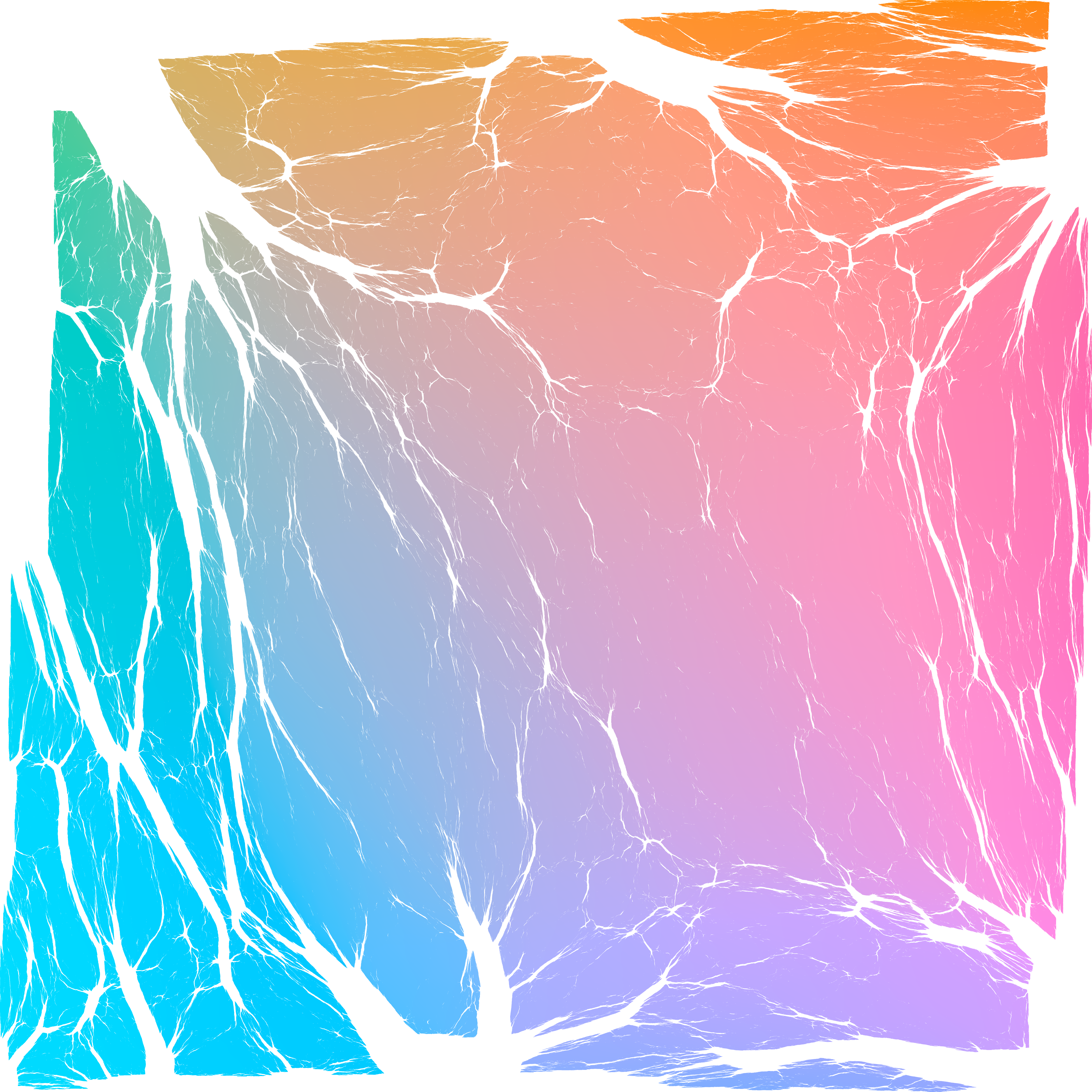}{The billion-point run of Section~3: 1{,}000{,}014{,}129 points of a
random walk on a $31{,}623\times31{,}623$ grid, after the default preset and the quality preset
had converged. Every point is drawn 75\% of the way from its input position to its assigned
cell, colored by input position, and the points are averaged over $10{,}000\times10{,}000$
pixels. White seams open where neighbouring cells hold
points from distant parts of the walk; they follow its folds.\label{fig:billion}}

\begin{landscape}
\section{A serial reference implementation}
\label{app:reference}

\noindent\begin{minipage}[t]{0.405\linewidth}\vspace{0pt}\raggedright
{\small This is the complete algorithm: the file \texttt{shufflesnap/reference.py} from the
package, split into its parts, each beside a diagram computed with its code. Without exact
ties it returns the same assignment as the compiled kernel; the package's tests check this
for every preset on six kinds of target, from an exact-fit square to surplus cells and a
random mask. The kernel adds threads, skips windows whose cells have not changed (which does
not change the result) and an optional time budget. Points are in grid units: cell $(x,y)$
has its center at $(x,y)$.\par}
\end{minipage}\hfill
\begin{minipage}[t]{0.565\linewidth}\vspace{0pt}
\begin{lstlisting}[firstline=1,lastline=12,firstnumber=1,numbers=left,numberstyle=\tiny\color{black!45},numbersep=6pt,frame=none,xleftmargin=1.6em,aboveskip=0pt,belowskip=0pt]
"""ShuffleSnap in NumPy and SciPy, written to be read: serial, unit cells.

Without exact ties it returns the same cells as the compiled kernel,
``shufflesnap.assign(points, grid, normalize="none", ...)`` (tested).
``snap(P, mask)`` is the default preset; ``w=5`` and ``w=12`` give the
fast and quality presets.
"""
from collections import defaultdict
from itertools import zip_longest

import numpy as np
from scipy.optimize import linear_sum_assignment
\end{lstlisting}
\end{minipage}

\vspace{1.4em}
\noindent\begin{minipage}[t]{0.405\linewidth}\vspace{0pt}\raggedright
\textbf{The schedule.}\par\smallskip
\includegraphics[width=\linewidth]{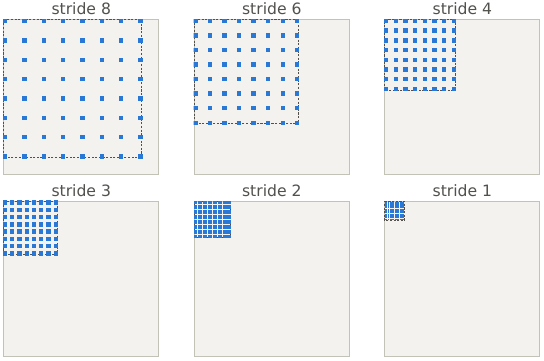}\par\smallskip
{\small A window always holds $w\times w$ cells, but at stride $s$ they lie $s$ cells apart, so
it spans $(w-1)s+1$ cells per axis (dashed). The first stride is the smallest power of two
with $ws\ge L$, so the first windows reach across the axis; each later stride is the last one
divided by \texttt{ratio} and rounded. Each axis has its own strides, and the shorter axis
waits at 1. Drawn: one window of the default preset ($w=8$) on a $64\times64$ grid at every
stride.\par}
\end{minipage}\hfill
\begin{minipage}[t]{0.565\linewidth}\vspace{0pt}
\begin{lstlisting}[firstline=15,lastline=34,firstnumber=15,numbers=left,numberstyle=\tiny\color{black!45},numbersep=6pt,frame=none,xleftmargin=1.6em,aboveskip=0pt,belowskip=0pt]
def strides(length, w, ratio):
    """Strides on one axis: the first window spans it, then divide by ratio."""
    s = 1
    while w * s < length:
        s *= 2
    out = []
    while s > 1 + 1e-9:
        out.append(max(1, round(s)))
        s /= ratio
    return out


def schedule(width, height, w, ratio):
    """Stride pairs (sx, sy) before stride 1; the shorter axis waits at 1."""
    sx, sy = strides(width, w, ratio), strides(height, w, ratio)
    pairs = []
    for pair in zip_longest(sx, sy, fillvalue=1):
        if pair != (1, 1) and pair not in pairs[-1:]:
            pairs.append(pair)
    return pairs
\end{lstlisting}
\end{minipage}

\clearpage
\noindent\begin{minipage}[t]{0.405\linewidth}\vspace{0pt}\raggedright
\textbf{The windows of one tiling.}\par\smallskip
\includegraphics[width=\linewidth]{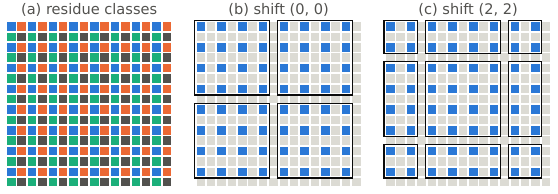}\par\smallskip
{\small At stride $(s_x,s_y)$ the cells fall into $s_xs_y$ residue classes $(x \bmod s_x,\,
y \bmod s_y)$ (a). In its class, cell $x$ is lattice column $x /\!/ s_x$, and tiles of $w$
lattice columns start at column \texttt{ox}. A window is the set of cells that share a class
and a tile (b, boxes). The four tilings of a round shift the tiles by half a window (c). Edge
windows are smaller, and masked cells never appear. Drawn with $w=4$, stride 2, class
$(0,0)$.\par}
\end{minipage}\hfill
\begin{minipage}[t]{0.565\linewidth}\vspace{0pt}
\begin{lstlisting}[firstline=37,lastline=44,firstnumber=37,numbers=left,numberstyle=\tiny\color{black!45},numbersep=6pt,frame=none,xleftmargin=1.6em,aboveskip=0pt,belowskip=0pt]
def windows(cx, cy, sx, sy, w, ox, oy):
    """One tiling: cells in the same residue class and the same tile."""
    tx = (cx // sx + w - ox) // w  # tiles start at lattice column ox
    ty = (cy // sy + w - oy) // w
    groups = defaultdict(list)
    for cell, key in enumerate(zip(cx % sx, cy % sy, tx, ty)):
        groups[key].append(cell)
    return [np.array(cells) for cells in groups.values()]
\end{lstlisting}
\end{minipage}

\vspace{1.4em}
\noindent\begin{minipage}[t]{0.405\linewidth}\vspace{0pt}\raggedright
\textbf{One window.}\par\smallskip
\includegraphics[width=\linewidth]{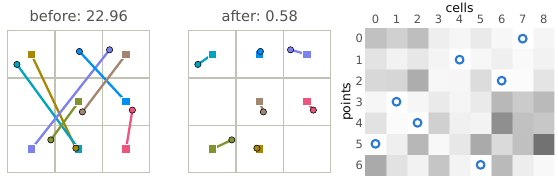}\par\smallskip
{\small The window's points are reassigned among all of its cells, empty ones included, by an
exact linear assignment on squared distances. The result is kept only if it lowers the
window's cost by more than a relative \texttt{tol}, so the cost never rises and ties cannot
cycle. \texttt{pos} gives each point's cell and \texttt{occ} each cell's point. Drawn: seven
points in a $3\times3$ window before and after, with summed squared distances, and the cost
matrix with the chosen entries.\par}
\end{minipage}\hfill
\begin{minipage}[t]{0.565\linewidth}\vspace{0pt}
\begin{lstlisting}[firstline=47,lastline=59,firstnumber=47,numbers=left,numberstyle=\tiny\color{black!45},numbersep=6pt,frame=none,xleftmargin=1.6em,aboveskip=0pt,belowskip=0pt]
def solve_window(P, C, cells, occ, pos, tol):
    """Reassign the window's points among its cells; keep it if better."""
    pts = occ[cells][occ[cells] >= 0]  # the points in these cells
    cost = ((P[pts, None] - C[None, cells]) ** 2).sum(-1)  # points x cells
    new = cells[linear_sum_assignment(cost)[1]]
    old_cost = ((P[pts] - C[pos[pts]]) ** 2).sum()
    new_cost = ((P[pts] - C[new]) ** 2).sum()
    if new_cost >= old_cost * (1 - tol):  # strict improvements only
        return False
    occ[cells] = -1
    occ[new] = pts
    pos[pts] = new
    return True
\end{lstlisting}
\end{minipage}

\clearpage
\noindent\begin{minipage}[t]{0.405\linewidth}\vspace{0pt}\raggedright
\textbf{The whole method.}\par\smallskip
\includegraphics[width=\linewidth]{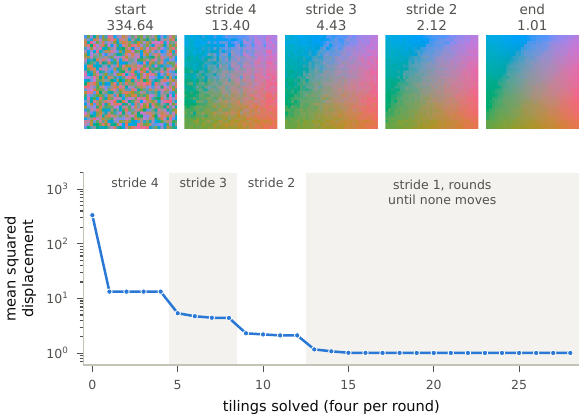}\par\smallskip
{\small The cells are the mask's usable entries in row-major order, and point $i$ starts in a
random cell \texttt{pos[i]}. A round solves the windows of the four tilings in turn. Each
coarse stage runs one round; then stride-1 rounds repeat until one moves nothing, a fixed
point of every window but not a proof of optimality. Drawn: 1{,}024 uniform points on a
$32\times32$ grid, colored by input position, after the start, each
coarse stage and the end (top), and the mean squared displacement in cells$^2$ after every
tiling (bottom): each stride halves it or better, and the last stride-1 round moves
nothing.\par}
\end{minipage}\hfill
\begin{minipage}[t]{0.565\linewidth}\vspace{0pt}
\begin{lstlisting}[firstline=62,lastline=83,firstnumber=62,numbers=left,numberstyle=\tiny\color{black!45},numbersep=6pt,frame=none,xleftmargin=1.6em,aboveskip=0pt,belowskip=0pt]
def snap(P, mask, w=8, ratio=2 ** 0.5, seed=0, tol=1e-12):
    """Cell of each point; P is (N, 2) in grid units, cells are row-major."""
    cy, cx = np.nonzero(np.asarray(mask, dtype=bool))
    C = np.stack([cx, cy], axis=1).astype(float)  # cell centers (x, y)
    rng = np.random.default_rng(seed)
    pos = rng.permutation(len(C))[:len(P)]  # random start: cell of point
    occ = np.full(len(C), -1)  # point in each cell, -1 if empty
    occ[pos] = np.arange(len(P))
    h = w // 2

    def one_round(sx, sy):  # four tilings, shifted by half a window
        moved = 0
        for ox, oy in [(0, 0), (0, h), (h, 0), (h, h)]:
            for cells in windows(cx, cy, sx, sy, w, ox, oy):
                moved += solve_window(P, C, cells, occ, pos, tol)
        return moved

    for sx, sy in schedule(mask.shape[1], mask.shape[0], w, ratio):
        one_round(sx, sy)
    while one_round(1, 1):  # stride 1 until nothing moves
        pass
    return pos
\end{lstlisting}
\end{minipage}
\end{landscape}

\end{document}